\PassOptionsToPackage{sort&compress}{natbib}
\makeatletter
\providecommand\input@path{}
\edef\input@path{{theme/}\input@path}
\makeatother
\let\ManuscriptBibStyle\bibliographystyle
\renewcommand

\documentclass[twocolumn,rmabstract]{theme/bioRxiv}
\usepackage{booktabs,tabularx}
\usepackage{fvextra,upquote,needspace}
\usepackage[most]{tcolorbox}
\newcommand{\PromptSection}[2]{%
  \par\Needspace{6\baselineskip}%
  \pdfbookmark[2]{S8.#1. #2}{prompt-section-#1}%
  \subhead{S8.#1\quad #2}}
\makeatletter
\newcommand{\PromptLine}[1]{\noindent\strut\FV@InsertBreaks{\FancyVerbFormatText}{#1}\strut\par}
\newcommand{\PromptWrap}{\let\FV@ProcessLine\PromptLine\raggedright\parindent=0pt\parskip=0pt\clubpenalty=10000\widowpenalty=10000}
\makeatother
\newcommand{\PromptFile}[2]{%
  \begin{tcolorbox}[enhanced,breakable,colback=black!3,colframe=black!32,
    colbacktitle=black!7,coltitle=black,fonttitle=\normalfont\rmfamily\bfseries\small,
    title={#1},title after break={#1 (continued)},boxrule=0.4pt,
    toprule at break=0.25pt,bottomrule at break=0.25pt,arc=0.8mm,
    left=2mm,right=2mm,top=1.4mm,bottom=1.4mm,toptitle=1mm,bottomtitle=1mm,
    before skip=6pt,after skip=7pt]
    \VerbatimInput[formatcom=\PromptWrap,fontsize=\fontsize{8.7}{11}\selectfont,breaklines=true,
      breakanywhere=true,breaksymbolleft={},breaksymbolright={},breakindent=0pt,
      breakautoindent=false]{journal-supp/prompts/#2}
  \end{tcolorbox}}

\usepackage{microtype}
\usepackage{etoolbox}
\newcommand{\JournalTitle}{Vision--language models as zero-shot annotators for animal pose estimation}

\newcommand{\JournalAuthor}{Genji Kawakita}

\newcommand{\JournalAffiliation}{Department of Bioengineering, Imperial College London, London, UK}

\hypersetup{hidelinks,pdftitle={\JournalTitle},pdfauthor={\JournalAuthor}}
\setcitestyle{numbers,square,comma}
\fancypagestyle{plain}{\fancyhf{}\fancyfoot[C]{\normalfont\small\thepage}%
  }
\makeatletter
\titleformat{name=\subsection,numberless}[block]{\raggedright\sffamily\normalsize\bfseries}{}{0pt}{#1}
\if@submit
  \let\section\oldsection
  \newcommand{\ManuscriptAbstract}{\par\noindent\textbf{Abstract.} Manually labelling anatomical keypoints in video remains a major bottleneck in animal pose estimation. Recent work suggests that vision--language models (VLMs) can draft these labels from plain-text descriptions, yet it remains unclear which models are reliable, whether self-reported annotation confidence can flag errors for review and how well their labels train downstream pose models. Here we benchmarked 13 general-purpose VLMs on three datasets spanning interacting mice, mouse locomotion and wild mammals. Leading models, led by Gemini 4 Neon, performed as reliably as individual human annotators. On interacting mice, several models agreed more closely with the multi-annotator consensus than individual humans did. Top models also generalized across camera views and species. On complex scenes with occlusion, self-reported annotation confidence helped flag uncertain placements for selective human review. Furthermore, DeepLabCut models trained on unedited VLM labels performed on par with human-trained models on locomotion recordings, closely reproducing paw trajectories while diverging mainly on landmarks without sharp visual boundaries, such as points along the tail. At roughly US\$0.03 to US\$7 per 100 images, keypoint annotation by VLMs paired with selective human review offers a practical alternative to manual labelling from scratch. To support this workflow, we developed Keypoint Draft, an open-source tool that lets researchers describe keypoints in plain language, review proposed labels and export them for training in DeepLabCut or SLEAP.
\par}
\else
  \usepackage{flushend}
  \appto\@maketitle{%
    \begin{minipage}{\textwidth}
    \begin{abstract}\noindent\textbf{Abstract.} Manually labelling anatomical keypoints in video remains a major bottleneck in animal pose estimation. Recent work suggests that vision--language models (VLMs) can draft these labels from plain-text descriptions, yet it remains unclear which models are reliable, whether self-reported annotation confidence can flag errors for review and how well their labels train downstream pose models. Here we benchmarked 13 general-purpose VLMs on three datasets spanning interacting mice, mouse locomotion and wild mammals. Leading models, led by Gemini 4 Neon, performed as reliably as individual human annotators. On interacting mice, several models agreed more closely with the multi-annotator consensus than individual humans did. Top models also generalized across camera views and species. On complex scenes with occlusion, self-reported annotation confidence helped flag uncertain placements for selective human review. Furthermore, DeepLabCut models trained on unedited VLM labels performed on par with human-trained models on locomotion recordings, closely reproducing paw trajectories while diverging mainly on landmarks without sharp visual boundaries, such as points along the tail. At roughly US\$0.03 to US\$7 per 100 images, keypoint annotation by VLMs paired with selective human review offers a practical alternative to manual labelling from scratch. To support this workflow, we developed Keypoint Draft, an open-source tool that lets researchers describe keypoints in plain language, review proposed labels and export them for training in DeepLabCut or SLEAP.
\end{abstract}
    \end{minipage}\par\vspace{1em}}
  \newcommand{\ManuscriptAbstract}{}
\fi
\makeatother

\let\bibliographystyle\ManuscriptBibStyle
\makeatletter
\renewcommand\@biblabel[1]{[#1]}
\makeatother
\expandafter\def\expandafter\UrlBreaks\expandafter{\UrlBreaks\do\/\do\-\do\.\do\:\do\_\do\<\do\>}
\providecommand{\doi}[1]{doi:\href{https://doi.org/#1}{\nolinkurl{#1}}}

\DeclareCaptionFormat{supplegend}{\normalfont\rmfamily\fontsize{10}{13}\selectfont #1#2#3}
\newcommand{\suppfig}[2]{\includegraphics[width=#1]{figures/supp-figure-#2/supp-figure-#2.pdf}}
\newcommand{\parthead}[1]{\par\medskip{\normalfont\rmfamily\bfseries\large #1\par}\smallskip}
\newcommand{\subhead}[1]{\par\vspace{6pt}{\normalfont\rmfamily\bfseries #1\par}\smallskip}
\newcommand{\figlegend}[2]{\par\noindent\begin{minipage}{\linewidth}\captionsetup{hypcap=false}\captionof{figure}{\textbf{#1} #2}\end{minipage}\par}
\newcommand{\tablelegend}[2]{\par\noindent\begin{minipage}{\linewidth}\captionsetup{hypcap=false}\captionof{table}{\textbf{#1} #2}\end{minipage}\par\smallskip}
\newcommand{\bookmarkfig}[2]{\pdfbookmark[1]{Figure S#1. #2}{pageFigS#1}}
\newcommand{\bookmarktbl}[2]{\pdfbookmark[1]{Table S#1. #2}{pageTblS#1}}

\newcommand{\tbl}[2]{\begin{center}\begin{tabular*}{\linewidth}{@{\extracolsep{\fill}}#1@{}}#2\end{tabular*}\end{center}}
\newcommand{\seclabel}[2]{\par\noindent\textbf{#1}\enspace #2\par}

\begin{document}

\title{\JournalTitle}
\author{\JournalAuthor}
\affil{\JournalAffiliation}
\date{}
\maketitle
\ManuscriptAbstract

\section*{Introduction}

Manually labelling anatomical keypoints across hundreds of video frames is a time-consuming step in animal pose estimation. Tools such as DeepLabCut, SLEAP and Lightning Pose allow researchers to track body parts of their choice throughout a recording once labelled examples are available \cite{ref1,ref2,ref3}. Preparing those examples requires someone to locate the same keypoints frame after frame, often deciding where a joint lies beneath fur or which limb belongs to which animal during an interaction \cite{labuguen2021macaquepose,parhy2026labels,ref6,segalin2021marsdata}.

Pretrained pose models can reduce this work. SuperAnimal tracks landmarks across a range of quadrupeds, and Mighty Mouse tracks detailed features of the mouse face and forelimbs \cite{ref4,paninski2026mightymouse}. Another approach is to specify the keypoints in words. Text-conditioned pose detectors can locate landmarks from descriptions \cite{zhang2023clamp,zhang2024kdsm,yang2024xpose,rusanovsky2025capex,kim2025capellm}, and general-purpose vision--language models (VLMs) can return image coordinates in response to a written prompt \cite{deitke2025molmo}. Shaevitz and colleagues recently used a VLM to annotate fruit-fly images and trained a SLEAP model on the resulting labels \cite{ref5}. For a researcher considering this approach, the practical questions are which model to use, how much the labels cost and which placements need checking before training.

Reliability matters both when a keypoint is labelled and when the resulting pose model is used to measure behaviour. Human annotators themselves can disagree about the position of an occluded paw \cite{ref6,segalin2021marsdata}. Comparing a model with several independent annotators provides a way to judge its accuracy against the variation among people labelling the same image. The downstream question is whether any differences matter for the movement being measured. A pose model might recover a paw trajectory accurately yet consistently place a point farther along the tail than intended.

Here we compared 13 general-purpose VLMs across three public benchmarks spanning interacting mice, dual-view mouse locomotion and 50 mammalian species. We measured annotation accuracy and cost, tested whether model-reported confidence could identify labels for review, and trained DeepLabCut models on the same images using either human or unedited VLM labels. On the locomotion benchmark, Gemini 4 Neon generated labels for an estimated US\$5.67 per 100 frames. Finally, to make this approach available to researchers working with their own recordings, we developed Keypoint Draft, an open-source tool for VLM-assisted pose annotation. Researchers can define keypoints in plain language, generate and review labels for their training frames, and export them directly to DeepLabCut or SLEAP.

\section*{Results}

\subsection*{Leading VLMs exceed human annotator agreement on MARS}

\begin{figure*}[!tp]
    \centering
    \linespread{1}\selectfont
    \includegraphics[width=\linewidth,height=0.64\textheight,keepaspectratio]{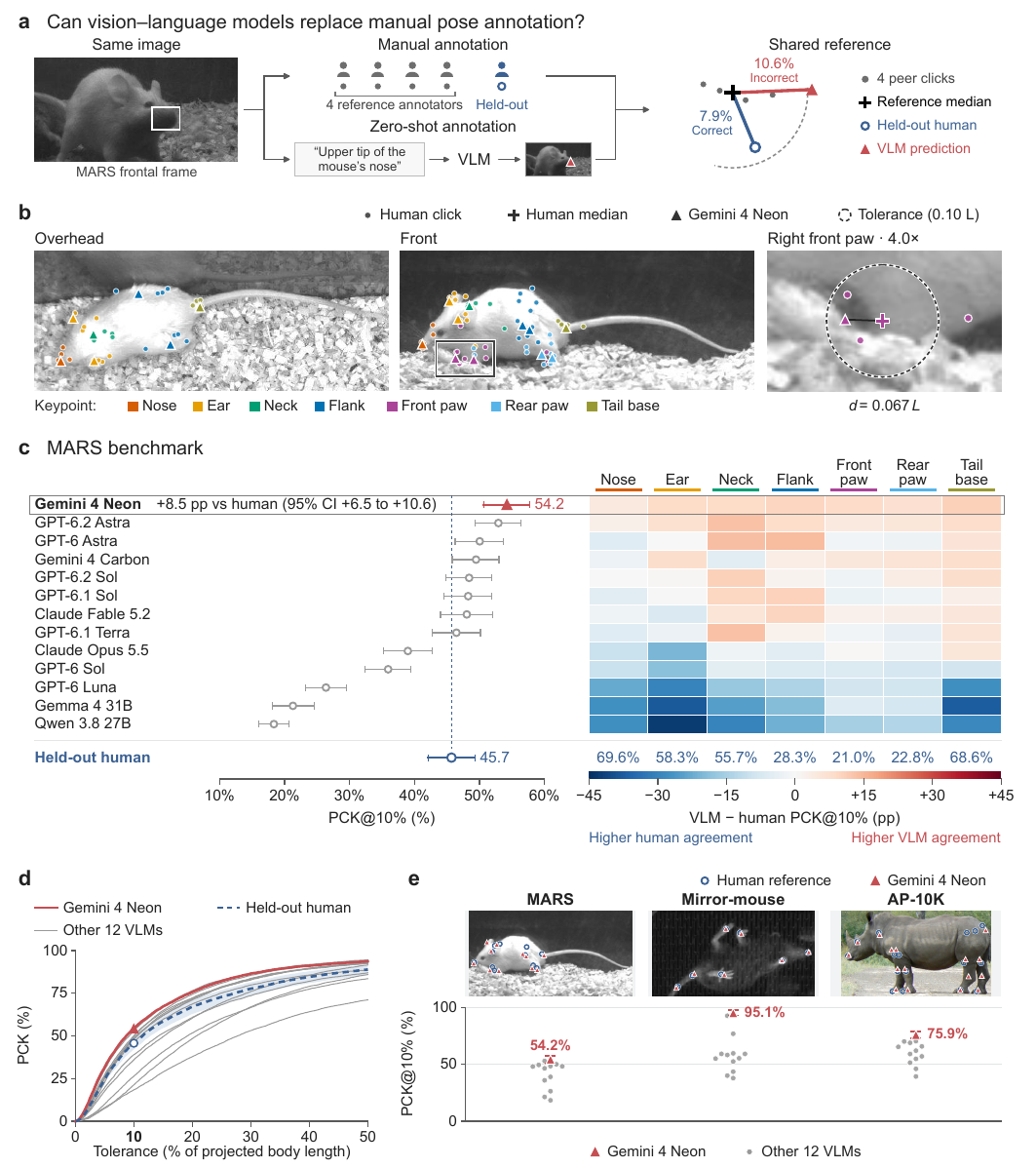}
    \caption{\protect\input{journal-text/legends/figure-1}}\label{fig:1}
  \end{figure*}

We tested whether vision--language models (VLMs) could locate keypoints on interacting mice as consistently as individual human annotators. Each of 13 models received a single MARS image, the coat colour of the target mouse and written keypoint definitions, without labelled examples or fine-tuning. Because annotators can disagree about where to place a keypoint, we compared each model and each individual annotator against the same human reference. Following Segalin et al. \cite{ref6}, we held out one annotator at a time and scored both that annotator's label and the model's prediction against the median position marked by the remaining annotators (Fig.~\ref{fig:1}a,b) \cite{ref6,segalin2021marsdata}.

Across 100 images from 50 paired overhead and frontal views, this procedure yielded 8,962 comparisons covering 1,800 keypoints. Individual annotators placed 45.7\% of keypoints within 10\% of body length of the median position marked by their peers (PCK@10\%). Eight of the 13 models scored above this benchmark (Fig.~\ref{fig:1}c and Table~S1). Gemini 4 Neon scored highest at 54.2\%, exceeding individual human agreement by 8.5 percentage points (95\% CI, 6.5--10.6). Its advantage persisted at both stricter and more permissive thresholds: 7.0 percentage points at 5\% of body length and 8.7 percentage points at 20\% (Fig.~\ref{fig:1}d). Other models showed substantially lower agreement, including Gemma 4 31B (21.3\% PCK@10\%) and Qwen 3.8 27B (18.4\%). Thus, even for the best-performing model, nearly half of the scored placements fell outside the 10\% threshold.

\subsection*{Generalization across views and species}

We next asked whether models that performed well on interacting mice could also locate keypoints in other camera views and across species. We evaluated them on two datasets using written keypoint descriptions without labelled examples or fine-tuning. On Mirror-mouse, which shows running mice from the side and below, Gemini 4 Neon and Gemini 4 Carbon achieved 95.1\% and 92.7\% PCK@10\%, respectively \cite{ref3,ref8,whiteway2024mirrormouse}. Across 50 mammalian species in AP-10K, Neon again scored highest (75.9\%), followed by Carbon (70.4\%) \cite{ref7} (Fig.~\ref{fig:1}e). Errors often occurred at joints obscured by fur or when a model placed a keypoint on a neighbouring animal (Fig.~S1).

\subsection*{Can model confidence guide annotation review?}

\begin{figure*}[!tp]
    \centering
    \linespread{1}\selectfont
    \includegraphics[width=\linewidth,height=\textheight,keepaspectratio]{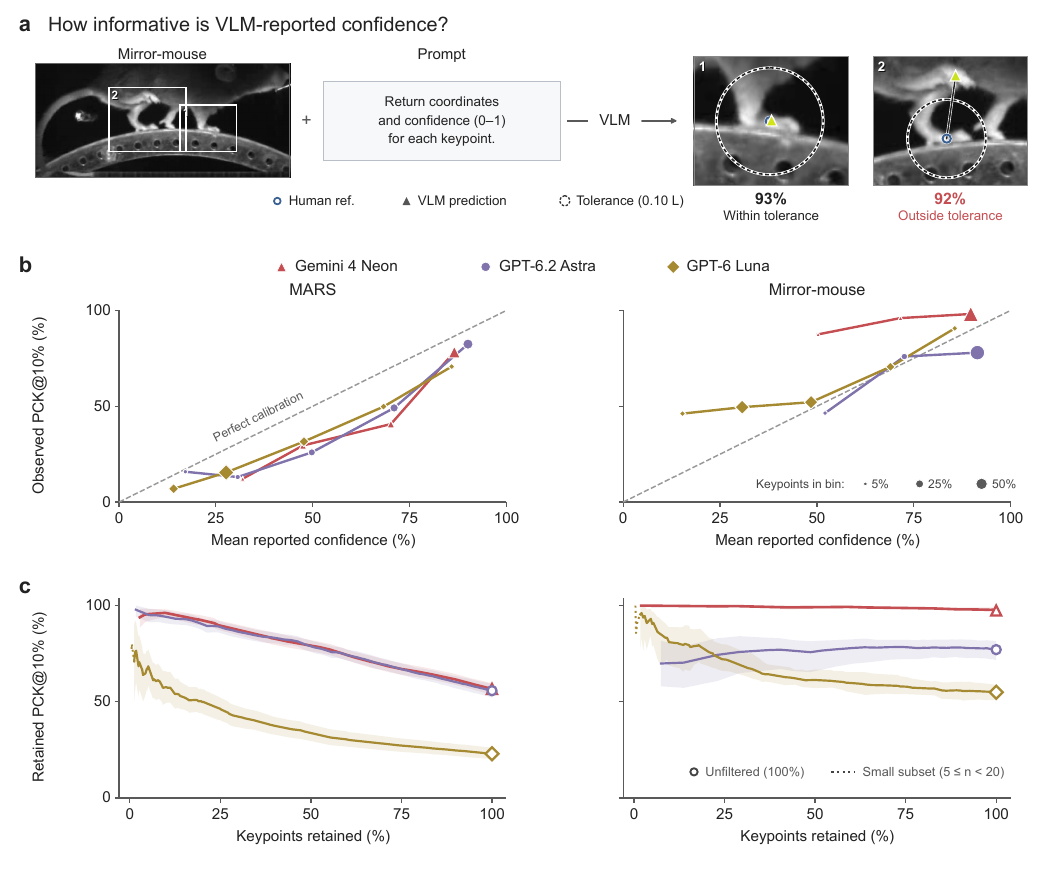}
    \caption{\protect\input{journal-text/legends/figure-2}}\label{fig:2}
  \end{figure*}

Some keypoints are harder to locate than others. We asked whether a model's confidence could help identify individual placements that need review, even after accounting for body part and camera view. On the same 100 MARS and 100 Mirror-mouse images, Gemini 4 Neon, GPT-6.2 Astra and GPT-6 Luna each estimated the probability that a predicted keypoint fell within 10\% of body length of the human reference (Fig.~\ref{fig:2}a).

On MARS, confidence helped identify errors in all three models beyond what could be predicted from body part and camera view alone (Table~S3b). Even Luna, which reported a mean confidence of 34.5\% while placing only 21.8\% of keypoints within the threshold, tended to assign lower confidence to its mistakes (Fig.~\ref{fig:2}b). To estimate the value of these scores for review, we simulated correcting the 20\% of placements with the lowest confidence. Compared with correcting the same number at random, confidence-guided review improved accuracy by 7.0 percentage points for both Neon and Astra and by 2.8 points for Luna.

On Mirror-mouse, confidence provided little additional information once body part and camera view were known (Fig.~\ref{fig:2}c and Table~S3b). Selecting placements by confidence improved accuracy by only 0.8--1.7 percentage points over random review. For Luna, disagreement with other models provided a better guide: correcting the 20\% of placements that differed most from Neon or Astra improved accuracy by 9.0 percentage points over random review (95\% CI, 8.1--10.0), compared with 1.7 points using Luna's own confidence (95\% CI, 0.6--3.1).

\subsection*{Pose models trained on VLM labels reproduce paw trajectories}

\begin{figure*}[!tp]
    \centering
    \linespread{1}\selectfont
    \includegraphics[width=\linewidth,height=\textheight,keepaspectratio]{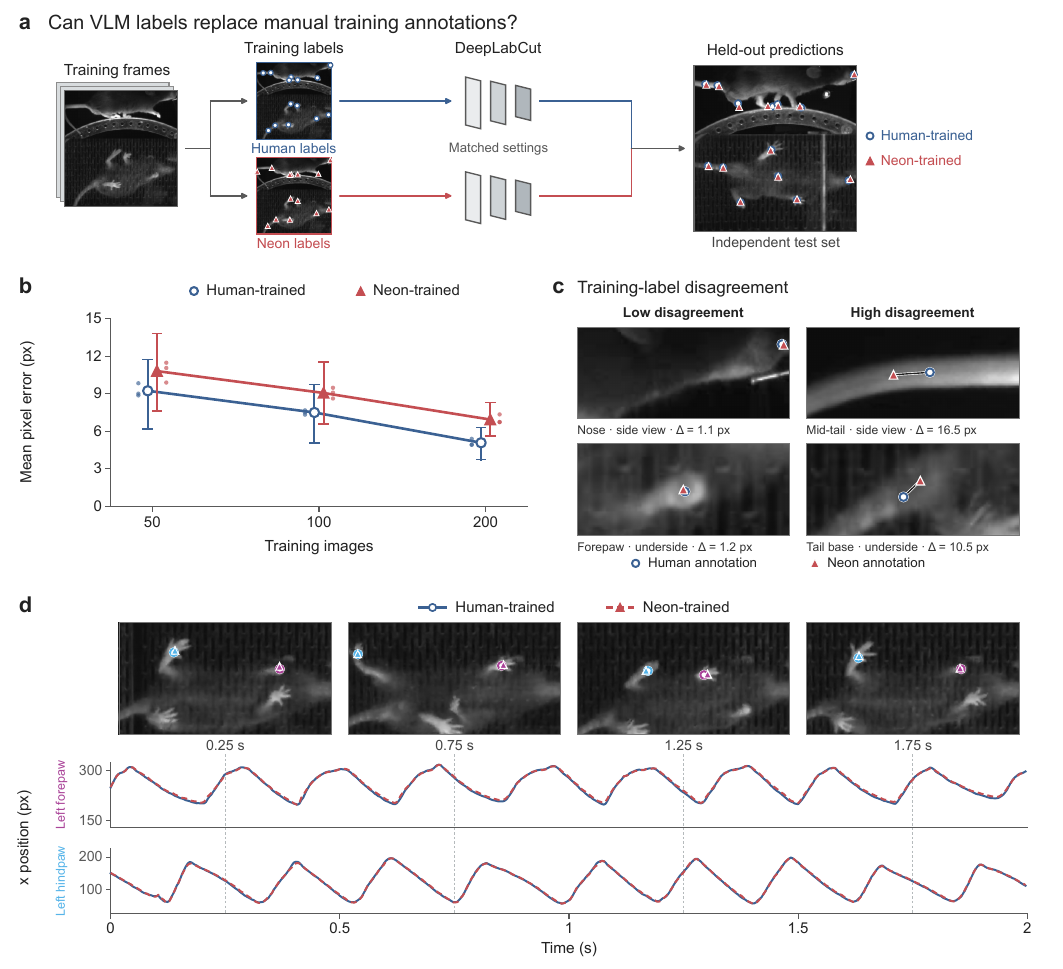}
    \caption{\protect\input{journal-text/legends/figure-3}}\label{fig:3}
  \end{figure*}

We asked whether a pose model trained on unedited VLM labels could recover the same paw movements as one trained on human labels. We trained paired DeepLabCut models \cite{ref1} on the same sets of 50, 100 or 200 Mirror-mouse frames, using either human annotations or Gemini 4 Neon predictions. Accuracy improved with training set size in both groups when tested on 253 frames from five recordings of previously unseen mice (Fig.~\ref{fig:3}a,b). With 200 training frames, Neon-trained and human-trained models achieved nearly identical PCK@10\% (97.5\% and 97.4\%, respectively), although mean error was higher for the Neon-trained models (6.94 versus 5.08 pixels; Fig.~S5 and Table~S4a).

The training labels helped explain this difference. Neon and human annotations differed by about one pixel for the side-view nose and underside forepaw, compared with 16.5 pixels for the side-view tail midpoint and 10.5 pixels for the underside tail base (Fig.~\ref{fig:3}c). The trained models retained this pattern on held-out recordings. Errors were similar for the paws and nose, while the largest differences occurred at the tail base and midpoint (Fig.~S6).

To compare the paw movements recovered by the two models, we applied the networks trained on 200 frames to a continuous two-second clip from a held-out recording. Over 500 consecutive frames of held-out locomotion video, the horizontal paw trajectories from the two models differed by a median of 2.37 pixels for the left forepaw and 1.23 pixels for the left hindpaw (Fig.~\ref{fig:3}d). These results show that a pose model trained on unedited VLM labels can capture paw movements during locomotion that closely match those recovered by a model trained on human labels.

\subsection*{Keypoint Draft for annotation and review}

\begin{figure*}[!tp]
    \centering
    \linespread{1}\selectfont
    \includegraphics[width=\linewidth,height=\textheight,keepaspectratio]{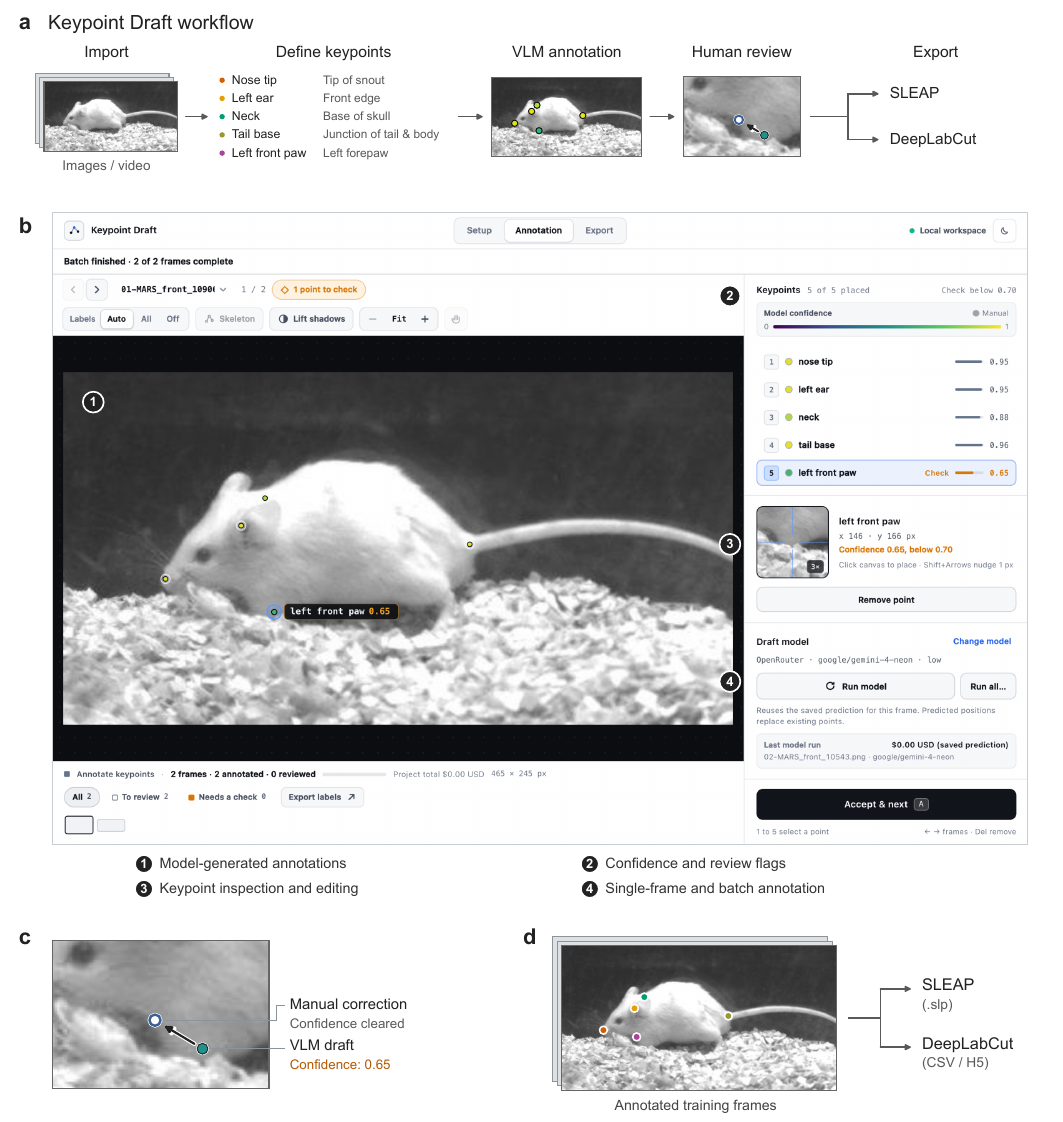}
    \caption{\protect\input{journal-text/legends/figure-4}}\label{fig:4}
  \end{figure*}

We developed Keypoint Draft to help researchers generate training labels for their own recordings from written keypoint descriptions (Fig.~\ref{fig:4}). In a local browser interface, users import images or sample frames from a video, identify the target animal and describe the keypoints. They can annotate frames in batches, flag low-confidence predictions for review and correct misplaced points. The tool preserves manual edits when a batch is rerun and exports labels for training in SLEAP (\texttt{.slp}) or DeepLabCut (CSV/H5) \cite{ref1,ref2}.

Across models and datasets, estimated API costs ranged from US\$0.03 to US\$7.23 per 100 images (Fig.~S4). On Mirror-mouse, Gemini 4 Neon labelled 200 training frames for US\$11.33. These labels were sufficient to train a pose model that recovered paw trajectories similar to those obtained with human training labels (Fig.~\ref{fig:3}d). For long recordings, this workflow keeps VLM costs tied to the size of the training set: researchers annotate a subset of frames and use the trained network to track the full recording.

\section*{Discussion}

Our results suggest that VLMs can automate much of the initial labelling from researchers' written descriptions of where to place each keypoint. On images of interacting mice, several vision--language models (VLMs) agreed more closely with the human consensus than individual annotators did. Model confidence helped identify errors on these images, although it offered little additional guidance on the locomotion recordings once body part and camera view were known. On Mirror-mouse, a pose model trained on unedited VLM labels produced paw trajectories similar to those of a model trained on human labels.

Whether these labels are adequate depends on the movement being measured. Despite nearly identical overall keypoint accuracy, the two pose models differed systematically in where they placed points along the tail. Agreement between paw trajectories is directly relevant to a study of locomotion, whereas a study of tail posture would require closer inspection of those labels. We evaluated downstream tracking on one locomotion dataset, and all three benchmarks were public before model release. Performance on newly acquired recordings therefore remains an important test. We also did not vary reasoning effort within models, so whether greater reasoning effort would improve keypoint accuracy enough to justify the additional cost remains unclear.

Previous work on manual annotation found that explicit geometric definitions can improve agreement when a landmark lacks a clear visual boundary \cite{parhy2026labels}. A recent study in fruit flies likewise found systematic differences in where humans and a VLM placed certain landmarks, even though the VLM labels successfully trained a SLEAP model \cite{ref5}. Our paired comparison shows how a pose model can carry these differences into new recordings. Inspecting a few examples early may therefore be more valuable than the number of labels alone would suggest. If a model consistently places a tail point farther from the body than intended, a researcher can refine the description and check the result before the same discrepancy recurs across the training set.

We developed Keypoint Draft to reduce the time researchers spend labelling videos by hand. Pretrained pose models already support direct tracking of predefined landmarks \cite{ref4,paninski2026mightymouse}. As foundation models develop, researchers may eventually be able to specify custom landmarks and track them in new recordings without preparing a labelled training set. For experiments that still require labels, Keypoint Draft lets researchers describe their keypoints once, inspect the proposed positions on a few representative frames and correct the placements that matter for their measurement. They can then use those labels to train a pose model in DeepLabCut or SLEAP. We hope Keypoint Draft helps researchers spend less time labelling frames by hand and more time answering the questions that motivated their experiments.

\section*{Methods}

\subsection*{Benchmark datasets and sampling}

We evaluated all models on the same 100 images from each of three public animal pose benchmarks. We excluded images used during prompt development.

\textbf{MARS.} The Mouse Action Recognition System (MARS) dataset contains synchronized overhead and frontal recordings of two freely interacting mice, one black and one white \cite{ref6}. We sampled 50 time points and used both views at each time point, yielding 100 images. In the initial benchmark, we submitted a separate request for each mouse, identified by coat colour (200 requests per model). We requested seven keypoints per mouse in the overhead view and 11 in the frontal view, for a total of 1,800 keypoints. The public archive includes individual labels from four to six annotators per frame \cite{segalin2021marsdata}. We used these labels to compare each model and each held-out annotator against the remaining annotators, measure disagreement among annotators and evaluate model-reported confidence.

\textbf{Mirror-mouse.} This dataset was collected to study how head-fixed running mice use their whiskers to negotiate obstacles \cite{ref8}. Each $396 \times 406$-pixel frame shows the mouse from the side and, through a mirror, from below \cite{ref3,whiteway2024mirrormouse}. We sampled 100 frames from the five held-out test recordings in the Lightning Pose benchmark \cite{ref3,whiteway2024mirrormouse}. In each view, models labelled the nose, four paws, tail base and midpoint of the tail, giving 14 anatomical keypoints per frame. We excluded obstacle markers. Of the 1,363 human-labelled keypoints, 1,328 had a valid nose-to-tail-base measurement in the same view. We used these to calculate PCK@10\%, the percentage of predictions within 10\% of that length from the human label.

\textbf{AP-10K.} We sampled two test images from each of 50 mammalian species, giving 100 images \cite{ref7}. For each image, we cropped the target animal using its bounding box and provided definitions for all 17 keypoints. For mammals that walk on their toes or hooves, the prompts mapped the AP-10K labels `hip' and `knee' to the stifle and hock, respectively \cite{ap10k2023faq} (Supplementary Section~S8). Of the 1,700 requested keypoints, 956 had reference coordinates and were marked visible (COCO visibility code 2). None were labelled as occluded (code 1). We calculated PCK using the 956 visible keypoints and excluded the 744 without reference coordinates (code 0; Fig.~S1).

\subsection*{Vision--language models}

We evaluated 13 general-purpose vision--language models, including commercial and open-weight models. The benchmark included Gemini 4 Neon and Carbon, GPT-6.2 Astra and Sol, GPT-6.1 Sol and Terra, GPT-6 Astra, Sol and Luna, Claude Fable 5.2, Claude Opus 5.5, Gemma 4 31B and Qwen 3.8 27B.

For the initial benchmark, we queried OpenAI models directly and all other models through OpenRouter, using a fixed provider for each model. For the confidence study, we queried Gemini 4 Neon through the Google API and GPT-6.2 Astra and GPT-6 Luna through the OpenAI API. Supplementary Section~S8 and Table~S5 give the exact model identifiers, coordinate systems and settings.

\subsection*{Zero-shot prompting}

Each request contained one unannotated image, written definitions of the keypoints and instructions for returning coordinates in JSON format. The prompt identified the target animal when needed. We provided no labelled examples or neighbouring video frames and did not fine-tune the models.

Within each dataset, all 13 models received the same keypoint definitions. In the initial benchmark, OpenAI and Anthropic models reported coordinates in pixels, whereas Gemini, Gemma and Qwen models used a $0$--$1{,}000$ scale. We converted all predictions to image pixels before scoring. The confidence study used the $0$--$1{,}000$ scale for all three models. Table~S3c compares accuracy across the two protocols, which also differed in their confidence instructions.

Instructions for hidden keypoints followed each dataset's annotation rules. On MARS, models gave their best estimate for occluded body parts \cite{segalin2021marsdata}. On Mirror-mouse, they distinguished partly hidden keypoints from those outside the frame. On AP-10K, models could infer a hidden joint's position from the visible limb and mark it as occluded. If the visible anatomy did not support an estimate, they returned no coordinates and marked the joint as unknown. Supplementary Section~S8 provides the prompts.

\subsection*{Keypoint accuracy and agreement with human annotators}

We measured the distance in pixels between each predicted keypoint and its reference position. On MARS and Mirror-mouse, the reference length was the projected nose-to-tail-base distance in the same camera view. On AP-10K, it was the square root of the target animal's bounding-box area. Our primary measure, PCK@10\%, was the percentage of eligible keypoints for which the prediction fell within 10\% of the reference length from the human label \cite{yang2013articulated}. Missing or invalid predictions counted as incorrect. Figures~\ref{fig:1}d and S3 show accuracy across distance thresholds. Table~S2 reports the percentage of keypoints for which each model returned valid coordinates.

On MARS, we compared each model with individual human annotators using the leave-one-annotator-out procedure of Segalin et al. \cite{ref6}. For each mouse in each image, we held out one annotator and took the median of the remaining annotators' coordinates separately for $x$ and $y$. We scored the held-out annotator and the model against this same reference. Across 8,962 paired comparisons per model, we calculated the difference between model and human PCK@10\%. To estimate 95\% confidence intervals, we resampled the 50 recording times with replacement 20,000 times, keeping both views, both mice, all keypoints and all annotators from each time together.

For the MARS heatmaps (Fig.~\ref{fig:1}c), we combined left and right ears and pooled corresponding left and right limb keypoints. We also tested whether humans and models tended to disagree on the same body parts (Fig.~S2). This analysis included the 678 overhead and 831 frontal keypoints for which all 13 models returned valid coordinates. For each keypoint, we calculated the mean distance between pairs of human labels and, separately, between pairs of model predictions. We divided both distances by the body length in the median human pose, averaged them by body part within each view, and compared the rankings using Spearman's correlation. We also repeated the comparison using distances in pixels and examined agreement within each body part and view.

\subsection*{Using agreement among models to flag keypoints for review}

We tested whether agreement with two other models could help identify reliable Gemini 4 Neon predictions. We selected Gemini 4 Carbon and GPT-6.2 Astra retrospectively. For each keypoint, we measured the distance from Neon's prediction to each of the other two predictions, using the image diagonal as the reference length (the crop diagonal on AP-10K). We accepted Neon's prediction only if both distances were within the cutoff. If either prediction was missing or exceeded the cutoff, we flagged the keypoint for manual review.

We evaluated the rule on one group at a time, holding out a recording time on MARS, a recording on Mirror-mouse or a species on AP-10K. Using human labels from the remaining groups, we chose the largest cutoff at which at least 95\% of accepted predictions were correct by PCK@10\%. A cutoff qualified only if it retained at least 30 keypoints with predictions from all three models across at least three groups. We then applied that cutoff to the held-out group. We calculated 95\% confidence intervals by resampling whole groups 10,000 times while keeping the fitted cutoffs fixed.

\subsection*{Confidence scores and keypoint errors}

We tested whether model-reported confidence reflected keypoint accuracy and whether it could help identify errors for review. Gemini 4 Neon, GPT-6.2 Astra and GPT-6 Luna each annotated the same 100 MARS and 100 Mirror-mouse images (600 requests in total). Each prompt included the full-resolution image and keypoint definitions for that view. Models reported coordinates on a $0$--$1{,}000$ scale and estimated the probability that each prediction was within 10\% of the mouse's projected nose-to-tail-base length from the human reference. Each request covered both mice on MARS or both views on Mirror-mouse (Supplementary Section~S8).

To assess calibration, we grouped predictions into five equal-width confidence bins and compared mean reported confidence with observed accuracy in each bin. Missing predictions had no confidence score and counted as incorrect when calculating PCK@10\% across all eligible keypoints. On MARS, we averaged the correctness scores across the available human peer references for each keypoint so that every keypoint contributed equally.

To test whether confidence helped identify errors beyond those expected from the body part and camera view, we compared two ridge logistic regression models. The first predicted correctness from the body part and view alone. The second also included reported confidence. We evaluated both models on held-out data, leaving out one synchronized recording time on MARS or one recording on Mirror-mouse at a time. We measured improvement as the reduction in Brier score, the mean squared difference between predicted probability and observed correctness \cite{Brier1950Verification,Murphy1973ProbabilityScore}. We also checked the result using a fixed split, fitting the models on 25 of 50 MARS recording times or two of five Mirror-mouse recordings and testing on the remainder (Table~S3b).

To assess whether confidence could guide review, we calculated PCK@10\% among predictions retained at each confidence threshold, keeping tied scores together \cite{Whitehead2022ReliableVQA}. Comparisons used keypoints with valid coordinates from all three models and a confidence score from the model being evaluated (1,675 MARS and 1,254 Mirror-mouse keypoints). We compared ranking by confidence with ranking by expected accuracy based on body part and view. We also simulated correcting the 20\% of predictions with the lowest confidence or the greatest disagreement with either of the other two models. This simulation assumed that every reviewed error was corrected (Fig.~\ref{fig:2}c).

We estimated 95\% confidence intervals by resampling whole MARS recording times (5,000 draws for Table~S3 and 1,000 for Fig.~\ref{fig:2}c) or by enumerating all 3,125 ordered resamples of the five Mirror-mouse recordings. Fitted probability scores remained fixed during resampling. For correlations between confidence and distance from the human reference, we recalculated ranks within each body part and camera view for every resample, assigning tied values their average rank (Table~S3d).

\subsection*{Training and evaluating DeepLabCut models}

We tested whether unedited Gemini 4 Neon labels could replace human labels for training a pose model. We trained paired DeepLabCut models on the same Mirror-mouse frames, using human labels for one model and Neon labels for the other \cite{ref1}. Training, validation and test sets came from separate recordings \cite{ref3,whiteway2024mirrormouse,mathis2021pretraining}. Within each pair, we used the same architecture, initial weights, data augmentation and minibatch order. We repeated training with three matched random seeds (2718, 2719 and 2720).

\textbf{Training data.} We selected nested sets of 50, 100 and 200 frames from 14 recordings, with at least 100 frames between samples from the same recording. Each image contained side and underside views and was resized to $256 \times 256$ pixels. Models predicted seven keypoints per view. The 50-, 100- and 200-frame sets contained 667, 1,345 and 2,701 Neon labels, respectively, compared with 676, 1,350 and 2,692 human labels. The annotation prompt and settings are described in Supplementary Section~S8.

\textbf{Training and checkpoint selection.} We used DeepLabCut 3.0.3 with the PyTorch backend, an ImageNet-pretrained ResNet-50 backbone, and stride-8 heatmap and location-refinement heads. We trained with Adam for 20,000 updates using batches of eight images, Gaussian noise and random rotations of up to $\pm 30^\circ$ applied with probability 0.5. The learning rate started at $10^{-4}$, decreased to $5 \times 10^{-5}$ at update 7,500 and to $10^{-5}$ at update 12,000. Every 2,500 updates, we evaluated each model on 146 human-labelled frames from three validation recordings. For testing, we selected the earliest checkpoint with the highest validation PCK@10\%, counting missing predictions as incorrect (Fig.~S5a).

\textbf{Held-out evaluation.} The test set contained 253 human-labelled frames from five recordings of three unseen mice. We measured Euclidean error in original image pixels for 3,426 keypoints and calculated PCK for the 3,318 with a valid nose-to-tail-base length in the corresponding view (Fig.~\ref{fig:3}, Figs.~S5 and S6, and Table~S4a). We also evaluated the trained models on the 100 frames used in the direct VLM benchmark (1,328 keypoints eligible for PCK; Table~S4b). We calculated 95\% percentile confidence intervals by resampling whole test recordings 10,000 times, keeping models with the same training set and seed paired. To compare continuous paw trajectories, we used the prespecified pair trained on 200 frames with seed 2718 and tracked the first 500 frames of one held-out recording (2~s at 250~Hz; Fig.~\ref{fig:3}d).

\subsection*{Annotation costs and tracking speed}

We used provider billing records where available and otherwise estimated API costs from token counts and published prices. We report costs per 100 or 1,000 frames (Fig.~S4).

We measured DeepLabCut ResNet-50 tracking speed on 256 validation frames, using batches of eight after 24 warm-up frames. We timed model prediction and keypoint decoding alone, then measured end-to-end processing time including video decoding and image preprocessing. Timing excluded model loading, training and manual review. All measurements used an NVIDIA GeForce RTX 3070 GPU with PyTorch 2.7.1 and CUDA 11.8.

\subsection*{Keypoint Draft annotation and export}

Keypoint Draft uses a local Python server and a browser interface. Users define keypoints in plain language and annotate individual frames or batches. Batch annotation can be resumed after interruption. Users can flag predictions below a chosen confidence threshold for review and correct them in the browser. The tool preserves manual edits during re-annotation and exports labels to SLEAP (\texttt{.slp}) and DeepLabCut (CSV/H5).

\subsection*{Statistical reporting}

We report two-sided 95\% bootstrap confidence intervals. For MARS, we resampled recording times, keeping both camera views and both mice together (20,000 resamples for direct PCK@10\%). For Mirror-mouse, we resampled whole recordings. We used all $5^5 = 3{,}125$ possible ordered resamples of the five recordings for the direct benchmark and confidence analyses, and 10,000 resamples for DeepLabCut test results. For direct accuracy on AP-10K, we resampled images within each of the 50 species (20,000 resamples).

For paired comparisons, we used the same resamples for both models and calculated their difference in each resample. When the resulting interval included zero, the data were compatible with no difference as well as with the other differences within the interval. Such an interval alone does not establish equivalence.

\section*{Data availability}

All benchmark images and human annotations are publicly available from the \href{https://doi.org/10.22002/D1.2011}{MARS pose archive} \cite{segalin2021marsdata}, the \href{https://doi.org/10.6084/m9.figshare.24993315.v1}{Mirror-mouse dataset} \cite{whiteway2024mirrormouse} and the \href{https://github.com/AlexTheBad/AP-10K}{AP-10K repository} \cite{ref7}. The accompanying source data include the list of images used in each benchmark, model predictions for each keypoint, inputs for the bootstrap analyses, DeepLabCut training and evaluation summaries, and the data underlying the figures. Supplementary Section~S8 describes the annotation procedures. The prompt archive contains the exact prompts and response formats used in the initial benchmark and confidence study.

\section*{Code availability}

Keypoint Draft is available under the MIT licence at \url{https://github.com/gen21kawa/keypoint-draft}. The manuscript includes accompanying scripts for benchmark evaluation, confidence calibration and DeepLabCut training and analysis.

\section*{Author contributions}

G.K. conceived and designed the study, developed Keypoint Draft, executed the benchmarking and downstream training experiments, analysed the data and wrote the manuscript.

\section*{Competing interests}

The author declares no competing interests.

\section*{References}
\bibliography{journal-text/references}

\clearpage
\onecolumn
\setcounter{figure}{0}
\setcounter{table}{0}
\renewcommand{\thefigure}{S\arabic{figure}}
\renewcommand{\thetable}{S\arabic{table}}
\captionsetup[figure]{format=supplegend,labelfont={bf,rm},labelsep=period,justification=justified,singlelinecheck=false,skip=10pt}
\captionsetup[table]{format=supplegend,labelfont={bf,rm},labelsep=period,justification=justified,singlelinecheck=false,skip=6pt}
\setlength{\belowcaptionskip}{0pt}
\setlength{\parindent}{0pt}
\renewcommand{\arraystretch}{1.24}

\pagestyle{plain}\thispagestyle{plain}\raggedbottom
{\normalfont\rmfamily\large Supplementary Information\par}\medskip
{\normalfont\rmfamily\bfseries\fontsize{21}{24}\selectfont
Vision--language models as zero-shot annotators\\for animal pose estimation\par}
\medskip
{\normalfont\rmfamily\large Genji Kawakita\par}
{\normalfont\rmfamily\small Department of Bioengineering, Imperial College London, London, UK\par}
\vspace{12pt}

\bookmarktbl{1}{Zero-shot keypoint localization accuracy across three public benchmarks}
\tablelegend{Zero-shot keypoint localization accuracy across three public benchmarks.}
{Thirteen general-purpose VLMs are ordered by descending MARS PCK@10\%. Each benchmark comprises 100 held-out images evaluated at a primary spatial tolerance of $0.10\,L$ ($10\%$ of dataset-specific reference scale $L$). Omitted, null or malformed coordinates on eligible keypoints are penalized as incorrect. Bracketed ranges denote two-sided 95\% cluster-bootstrap confidence intervals.}
\tbl{lccc}{
\toprule Model & MARS & Mirror-mouse & AP-10K\\
& \multicolumn{3}{c}{PCK@10\%, \% [95\% CI]}\\\midrule
Gemini 4 Neon & 54.2 [50.7, 57.7] & 95.1 [93.1, 97.7] & 75.9 [73.2, 78.7] \\
GPT-6.2 Astra & 52.9 [49.4, 56.4] & 76.9 [73.1, 80.5] & 70.1 [67.5, 72.6] \\
GPT-6 Astra & 50.0 [46.3, 53.7] & 52.5 [48.6, 57.8] & 68.9 [66.2, 71.6] \\
Gemini 4 Carbon & 49.5 [45.8, 53.0] & 92.7 [91.1, 94.2] & 70.4 [67.4, 73.4] \\
GPT-6.2 Sol & 48.4 [44.8, 51.9] & 59.6 [53.4, 63.0] & 65.8 [62.8, 68.8] \\
GPT-6.1 Sol & 48.3 [44.6, 51.9] & 59.2 [54.3, 62.0] & 65.4 [62.7, 68.0] \\
Claude Fable 5.2 & 48.1 [44.0, 52.0] & 55.0 [51.6, 58.3] & 62.0 [58.8, 65.1] \\
GPT-6.1 Terra & 46.5 [42.7, 50.2] & 37.9 [32.2, 42.0] & 59.1 [55.7, 62.3] \\
Claude Opus 5.5 & 39.0 [35.2, 42.7] & 58.2 [54.9, 61.9] & 54.8 [50.8, 58.8] \\
GPT-6 Sol & 36.0 [32.4, 39.4] & 55.3 [51.2, 58.0] & 57.0 [53.8, 60.1] \\
GPT-6 Luna & 26.4 [23.2, 29.5] & 43.5 [39.6, 47.8] & 46.0 [42.5, 49.4] \\
Gemma 4 31B & 21.3 [18.2, 24.6] & 59.2 [55.5, 62.5] & 51.5 [48.2, 54.7] \\
Qwen 3.8 27B & 18.4 [16.1, 20.7] & 40.1 [36.8, 43.2] & 39.3 [36.6, 42.1] \\
\space
\bottomrule}

\subhead{Reference positions, distance scales and bootstrap confidence intervals}
At PCK@10\%, a predicted keypoint counts as correct if it lies within 10\% of a reference length from the reference keypoint position. Below, we describe how the reference position and length were defined for each dataset and which observations were resampled together to calculate confidence intervals.
\smallskip
\seclabel{MARS.}{We analysed 50 recording instants, each captured simultaneously from overhead and frontal cameras. This yielded 100 images with two mice per image. Each pose had four to six independent crowd-worker submissions. We held out one submission at a time and defined the reference position of each keypoint as the median of the remaining annotators' coordinates, calculated separately for $x$ and $y$. We scored both the held-out human annotation and the zero-shot VLM prediction against this same reference. The reference length was the projected distance from nose to tail base in the peer consensus pose for that view. Repeating the procedure across annotators yielded 8,962 eligible paired comparisons from 1,800 unique landmark instances. To calculate confidence intervals, we generated 20,000 bootstrap samples, each by drawing 50 recording instants with replacement. Both camera views, both mice, all landmarks and all annotator submissions from a given instant were kept together.}
\smallskip
\seclabel{Mirror-mouse.}{We analysed 100 frames from five held-out locomotion recordings. The human annotation supplied the reference position for each keypoint. Because the mouse appears from two angles in each frame, we measured the projected nose-to-tail-base distance separately in the direct lateral view and the mirror-reflected ventral view. Of 1,363 human-annotated landmarks, 1,328 had a valid reference length in the corresponding view and were eligible for scoring. To calculate confidence intervals, we resampled whole recordings, retaining all frames and landmarks from each selected recording. Each bootstrap sample contained five recordings drawn with replacement from the original five. We evaluated all $5^5 = 3{,}125$ possible ordered resamples.}
\smallskip
\seclabel{AP-10K.}{We analysed 100 test images cropped around the target animals, with two images from each of 50 mammalian species. The dataset annotations supplied 956 reference keypoint positions, all marked visible (COCO visibility code 2). The reference length for each animal was the square root of its bounding-box area, $\sqrt{\mathrm{width}\times\mathrm{height}}$. To calculate confidence intervals, we generated 20,000 bootstrap samples. In each sample, we drew two images with replacement within each species, retaining all keypoints from each selected image. Every sample therefore contained the same 50 species in equal proportions. The intervals reflect variation in which images represent those species.}

\clearpage\bookmarktbl{2}{Percentage of keypoints labelled by each of the 13 vision--language models}
\tablelegend{Percentage of keypoints labelled by each of the 13 vision--language models.}
{A keypoint counted as labelled if the model returned finite coordinates within the image, even if it marked the wrong location. For MARS, we calculated coverage in two ways: once across 1,800 unique keypoints and once across 8,962 comparisons with human references. The two estimates differed by at most 0.1 percentage points for every model. For Mirror-mouse, we used the 1,328 keypoints with a valid body-length measurement in the corresponding view. For AP-10K, we used all 956 keypoints marked as visible.}
\tbl{lrrrr}{
\toprule Model & MARS (8,962 comp.) & MARS (1,800 loc.) & Mirror-mouse & AP-10K\\\midrule
Gemini 4 Neon & 99.2 & 99.2 & 97.5 & 93.0 \\
GPT-6.2 Astra & 99.8 & 99.8 & 89.6 & 93.8 \\
GPT-6 Astra & 100.0 & 100.0 & 92.5 & 93.2 \\
Gemini 4 Carbon & 100.0 & 100.0 & 96.3 & 90.4 \\
GPT-6.2 Sol & 100.0 & 100.0 & 82.5 & 95.1 \\
GPT-6.1 Sol & 100.0 & 100.0 & 95.6 & 91.6 \\
Claude Fable 5.2 & 100.0 & 100.0 & 95.2 & 81.6 \\
GPT-6.1 Terra & 94.1 & 94.1 & 74.8 & 81.6 \\
Claude Opus 5.5 & 99.8 & 99.8 & 92.4 & 85.1 \\
GPT-6 Sol & 100.0 & 100.0 & 91.0 & 92.7 \\
GPT-6 Luna & 98.8 & 98.8 & 76.4 & 91.1 \\
Gemma 4 31B & 100.0 & 100.0 & 98.9 & 95.6 \\
Qwen 3.8 27B & 90.1 & 90.1 & 87.3 & 88.1 \\
\space
\bottomrule}

\clearpage\bookmarkfig{1}{Keypoint predictions by Gemini 4 Neon on wild mammals in AP-10K}
\begin{center}\suppfig{\linewidth}{1}\end{center}
\figlegend{Keypoint predictions by Gemini 4 Neon on wild mammals in AP-10K.}
{\textbf{a}, Accuracy by body part. Of 956 visible keypoints, Neon placed 726 within the scoring threshold, placed 163 outside it and omitted 67. The threshold was 10\% of the square root of the animal's bounding-box area. Left and right keypoints are grouped by body part. \textbf{b}, Predictions for unlabelled keypoints. AP-10K provided no coordinates for 744 keypoints (visibility code 0). Neon predicted positions for 126 of them. The prompt allowed Neon to infer the position of a hidden joint from visible parts of the limb. For example, Neon predicted the position of the antelope's left elbow and marked it as occluded. Without a human reference, we could verify neither its visibility nor its position. All 956 human-labelled keypoints in this sample were marked visible (code 2), and none were marked occluded (code 1). \textbf{c}, Highest- and lowest-scoring examples. Among the 50 animals with at least ten human-labelled keypoints, Neon placed all 16 keypoints within the threshold on the antelope and 2 of 12 on the spider monkey. Colours indicate body regions (head, torso, tail, forelimbs and hindlimbs). Circles show human labels and triangles show Neon predictions. Lines connect predictions to their human labels when the error exceeds the threshold. Crosses mark keypoints Neon omitted. Photographs cropped and annotated from Yu et al., AP-10K (CC BY 4.0).}

\clearpage\bookmarkfig{2}{Human annotators and vision--language models tend to disagree on the same body parts in MARS}
\begin{center}\suppfig{\linewidth}{2}\end{center}
\figlegend{Human annotators and vision--language models tend to disagree on the same body parts in MARS.}
{Each point represents one body part in one camera view. All 13 models labelled 678 keypoints across seven body parts in overhead images and 831 across eleven body parts in frontal images. For each keypoint, we measured the distances between pairs of human labels and between pairs of model predictions. We divided these distances by the projected nose-to-tail-base length, averaged them by body part and compared the rankings using Spearman's $\rho$. Using raw pixel distances, $\rho$ was 0.43 overhead (95\% CI 0.32--0.82) and 0.79 frontally (0.59--0.89). Within the same body part and view, human disagreement correlated with disagreement among models ($\rho = 0.32$, 95\% CI 0.24--0.39) and more weakly with Gemini 4 Neon's error ($\rho = 0.20$, 0.12--0.27). Confidence intervals were calculated by resampling the 50 paired recording times 2,000 times.}

\clearpage\bookmarkfig{3}{Keypoint accuracy across distance thresholds on MARS, Mirror-mouse and AP-10K}
\begin{center}\suppfig{\linewidth}{3}\end{center}
\figlegend{Keypoint accuracy across distance thresholds on MARS, Mirror-mouse and AP-10K.}
{For each of the 13 models, the curve shows the percentage of correct keypoints (PCK) at thresholds from 0\% to 20\% of the reference length. At the 10\% threshold (vertical dotted line), a prediction counts as correct if its distance from the human reference is at most 10\% of that length. Missing or invalid predictions count as incorrect at every threshold. \textbf{a}, MARS. Each model and each held-out human annotator were scored against the median position marked by the remaining annotators (8,962 comparisons). The reference length was the projected nose-to-tail-base distance in the median pose. The dashed blue curve shows individual human performance. \textbf{b}, Mirror-mouse. Accuracy was evaluated on 1,328 keypoints. The reference length was the projected nose-to-tail-base distance measured separately in each camera view. \textbf{c}, AP-10K. Accuracy was evaluated on 956 visible keypoints. The reference length was the square root of the target animal's bounding-box area. Labels on the right rank models by accuracy at the 20\% threshold. Gemini 4 Neon is highlighted in red and Gemini 4 Carbon in green.}

\clearpage\bookmarkfig{4}{API cost and keypoint accuracy for 13 vision--language models}
\begin{center}\includegraphics[width=\linewidth,height=0.68\textheight,keepaspectratio]{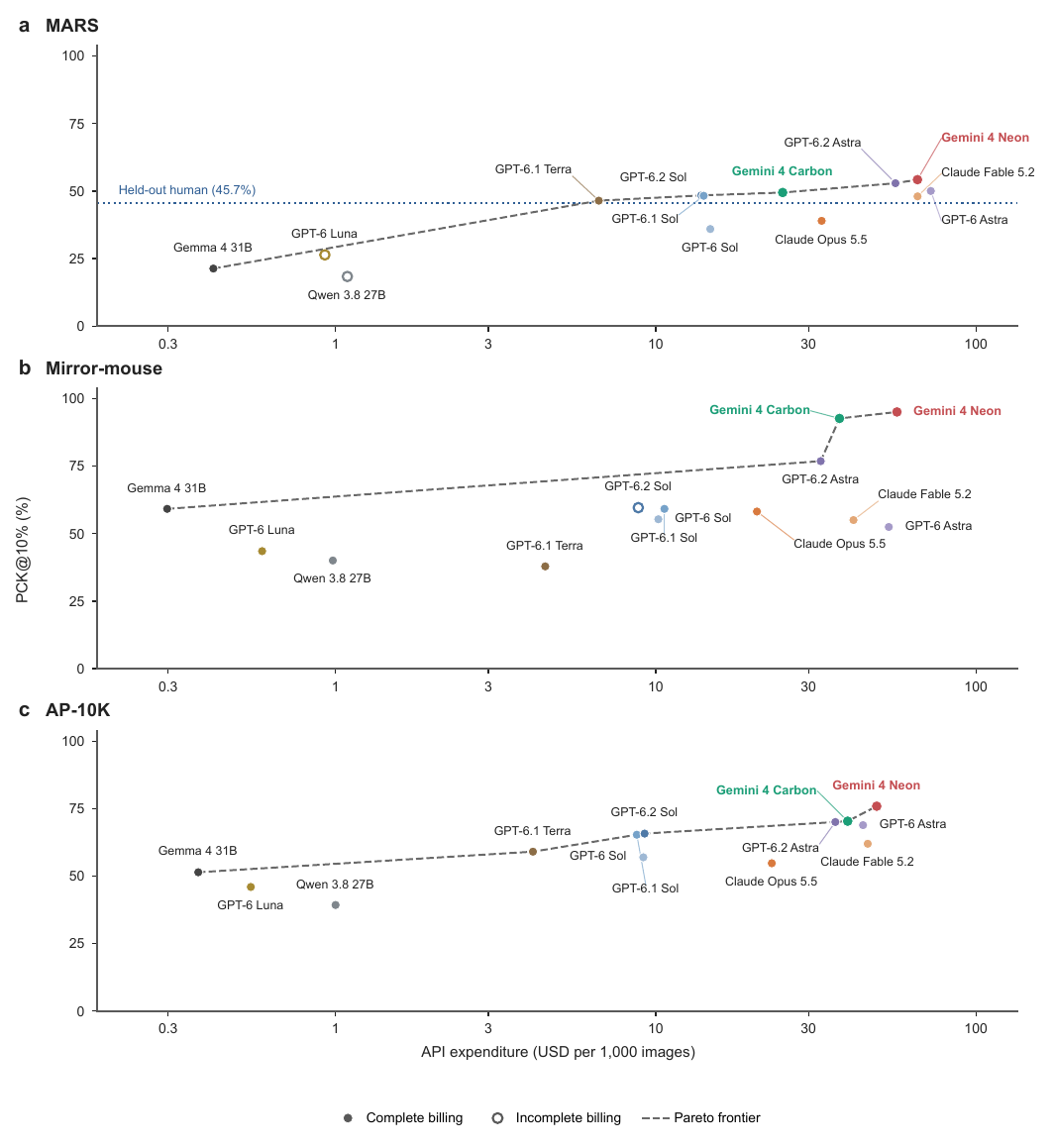}\end{center}
\figlegend{API cost and keypoint accuracy for 13 vision--language models.}
{Each point shows one model's estimated API cost per 1,000 images (horizontal axis, log scale) and its keypoint accuracy at the 10\% distance threshold (PCK@10\%). Estimates use recorded charges or token prices from 200 requests per model on MARS (\textbf{a}), 100 on Mirror-mouse (\textbf{b}) and 100 on AP-10K (\textbf{c}). Costs exclude human review, model training and workstation use. The blue dotted line in \textbf{a} marks individual human agreement (45.7\%). Filled circles indicate complete billing records. Open circles show minimum costs for three runs with one unlogged request each (GPT-6 Luna and Qwen 3.8 27B on MARS, and GPT-6.2 Sol on Mirror-mouse). Among models with complete records, the dashed grey line connects those that were more accurate than every cheaper model.}

\clearpage\bookmarktbl{3}{How well did model-reported confidence identify keypoint errors?}
\tablelegend{How well did model-reported confidence identify keypoint errors?}
{Gemini 4 Neon, GPT-6.2 Astra and GPT-6 Luna each annotated the same 100 MARS frames and 100 Mirror-mouse frames. For each keypoint, the model estimated the probability that its prediction lay within 10\% of the reference length from the human label. Each row reports results for one model on one dataset. \textbf{Confidence and accuracy.} We report the number of predictions with confidence scores, their mean confidence and the percentage that were correct (PCK@10\%). A separate accuracy column includes all eligible keypoints and counts missing predictions as incorrect. \textbf{Error detection.} AUROC measures how well low confidence identified incorrect predictions (0.5 indicates chance). Brier score gain measures whether adding confidence improved predictions of correctness beyond what could be predicted from body part and camera view alone. Positive values indicate improvement on held-out data. These comparisons used keypoints for which all three models returned valid coordinates and the model being evaluated reported a valid confidence score. The 95\% confidence intervals were calculated by resampling paired recording times for MARS and whole recordings for Mirror-mouse.}
\begingroup\renewcommand{\arraystretch}{1.08}\setlength{\topsep}{3pt}
\subhead{a\quad Confidence score availability, mean confidence and observed accuracy}
{\small\setlength{\tabcolsep}{3pt}
\tbl{lrrrrrrr}{\toprule Dataset / model & Eligible & Valid & Scored & Matched & Levels & Mean conf. & Observed\\\midrule
MARS / Neon & 1,800 & 1,701 & 1,701 & 1,675 & 41 & 0.72 & 0.56\\
MARS / Astra & 1,800 & 1,781 & 1,781 & 1,675 & 86 & 0.69 & 0.53\\
MARS / Luna & 1,800 & 1,774 & 1,774 & 1,675 & 85 & 0.34 & 0.22\\
Mirror-mouse / Neon & 1,328 & 1,323 & 1,323 & 1,254 & 26 & 0.87 & 0.98\\
Mirror-mouse / Astra & 1,328 & 1,260 & 1,260 & 1,254 & 58 & 0.87 & 0.77\\
Mirror-mouse / Luna & 1,328 & 1,321 & 1,321 & 1,254 & 85 & 0.45 & 0.56\\
\bottomrule}}
\subhead{b\quad Error detection using confidence alone and after accounting for body part and camera view}
{\fontsize{8.5}{10.8}\selectfont\setlength{\tabcolsep}{1pt}
\tbl{lcccccc}{\toprule Dataset / model & AUROC [95\% CI] & AP / error rate & Baseline Brier & + confidence & Brier gain [95\% CI] & Fixed gain\\\midrule
MARS / Neon & 0.80 [0.78, 0.82] & 0.72 / 0.43 & 0.194 & 0.177 & $+0.0166$ [$+0.0096$, $+0.0242$] & $+0.0126$\\
MARS / Astra & 0.81 [0.78, 0.82] & 0.74 / 0.44 & 0.202 & 0.176 & $+0.0261$ [$+0.0185$, $+0.0337$] & $+0.0205$\\
MARS / Luna & 0.72 [0.68, 0.76] & 0.88 / 0.77 & 0.158 & 0.149 & $+0.0086$ [$+0.0035$, $+0.0140$] & $+0.0038$\\
Mirror-mouse / Neon & 0.77 [0.66, 0.83] & 0.18 / 0.03 & 0.023 & 0.021 & $+0.0018$ [$-0.0016$, $+0.0039$] & $-0.0023$\\
Mirror-mouse / Astra & 0.51 [0.43, 0.56] & 0.26 / 0.23 & 0.157 & 0.157 & $+0.0005$ [$-0.0014$, $+0.0020$] & $-0.0006$\\
Mirror-mouse / Luna & 0.60 [0.56, 0.66] & 0.52 / 0.45 & 0.210 & 0.210 & $+0.0009$ [$-0.0012$, $+0.0043$] & $+0.0022$\\
\bottomrule}}
\subhead{c\quad Keypoint accuracy (PCK@10\%) with and without a request for confidence scores}
{\small
\tbl{lrrr}{\toprule Dataset / model & Direct-benchmark PCK@10\% (\%) & Event-defined PCK@10\% (\%) & Difference (pp) [95\% CI]\\\midrule
MARS / Neon & 54.2 & 53.1 & $-1.1$ [$-2.7$, $+0.4$]\\
MARS / Astra & 52.8 & 52.7 & $-0.1$ [$-1.6$, $+1.3$]\\
MARS / Luna & 26.5 & 21.5 & $-5.0$ [$-7.4$, $-2.6$]\\
Mirror-mouse / Neon & 95.1 & 97.2 & $+2.1$ [$+0.9$, $+3.2$]\\
Mirror-mouse / Astra & 76.9 & 73.0 & $-3.8$ [$-9.9$, $+1.4$]\\
Mirror-mouse / Luna & 43.5 & 55.5 & $+12.0$ [$+6.7$, $+16.9$]\\
\bottomrule}}
\subhead{d\quad Relationship between confidence and distance from the human label within each body part and camera view}
{\small
\tbl{lrrrr}{\toprule Dataset / model & Scored predictions & Clusters & Spearman $\rho$ & Grouped 95\% CI\\\midrule
MARS / Neon & 1,701 & 50 & $-0.387$ & [$-0.454$, $-0.312$]\\
MARS / Astra & 1,781 & 50 & $-0.449$ & [$-0.501$, $-0.389$]\\
MARS / Luna & 1,774 & 50 & $-0.282$ & [$-0.370$, $-0.185$]\\
Mirror-mouse / Neon & 1,323 & 5 & $-0.121$ & [$-0.237$, 0.002]\\
Mirror-mouse / Astra & 1,260 & 5 & $-0.217$ & [$-0.248$, $-0.169$]\\
Mirror-mouse / Luna & 1,321 & 5 & $-0.098$ & [$-0.191$, $-0.026$]\\
\bottomrule}}
\endgroup

\clearpage\bookmarkfig{5}{DeepLabCut validation convergence dynamics and paired test-set error contrasts}
\begin{center}\suppfig{\linewidth}{6}\end{center}
\figlegend{Validation learning trajectories and paired out-of-distribution pixel-error differences for Mirror-mouse DeepLabCut networks.}
{\textbf{a}, Validation convergence of paired human-supervised and Neon-supervised DeepLabCut ResNet-50 models trained on identical 50-, 100- or 200-frame subsets from 14 recordings and evaluated every 2,500 updates through update 20,000 across 146 validation frames from three independent recordings. Traces show three-seed means (seeds 2718, 2719 and 2720; ribbons span $\pm 1$~s.d.) for native-pixel Euclidean error (left) and inclusive PCK@10\% (right); open markers denote the earliest checkpoint attaining peak validation PCK@10\% for each seed (selected update counts in thousands annotated above each panel), which entered held-out testing. \textbf{b}, Paired Neon-minus-human difference in mean Euclidean pixel error across 253 held-out frames from five out-of-distribution test recordings (3,426 eligible keypoints), with 95\% percentile intervals across 10,000 recording-cluster bootstrap draws.}

\clearpage\bookmarktbl{4}{DeepLabCut tracking accuracy on Mirror-mouse using human or Gemini 4 Neon training labels}
\tablelegend{DeepLabCut tracking accuracy on Mirror-mouse using human or Gemini 4 Neon training labels.}
{We trained paired DeepLabCut ResNet-50 models on the same sets of 50, 100 or 200 frames from 14 recordings, using either human labels or unedited Neon labels. Each larger set included the smaller sets. Both models used the same three random seeds (2718, 2719 and 2720). We evaluated each run every 2,500 updates through 20,000 updates on 146 validation frames from three separate recordings. For testing, we selected the earliest checkpoint with the highest validation PCK@10\%. The full test set comprised five recordings of three mice unseen during training. We measured mean keypoint error in original image pixels across 3,426 keypoints. Of these, 3,318 had a valid nose-to-tail-base length in the corresponding camera view. We used these keypoints to calculate PCK at 5\%, 10\% and 20\% of that length, counting missing predictions as incorrect. We also evaluated the trained models on the 100 test frames from the direct VLM benchmark. On the same 1,328 eligible keypoints, Neon achieved 95.1\% PCK@10\% when annotating the frames directly. Differences are calculated as Neon-trained minus human-trained. Positive PCK differences and negative pixel-error differences favour Neon labels. Brackets show 95\% confidence intervals from 10,000 resamples of whole test recordings, keeping models paired by training set and random seed.}
\subhead{a\quad Full test set (253 frames)}
\begingroup\small\renewcommand{\arraystretch}{1.08}
\tbl{llrrr}{\toprule Training budget & Metric & Human-trained & Neon-trained & Neon $-$ Human [95\% CI]\\\midrule
50 images & Mean Euclidean error (px) & 9.24 & 10.81 & $+1.57$ [$+0.65$, $+2.10$]\\
100 images & Mean Euclidean error (px) & 7.50 & 9.06 & $+1.56$ [$+1.27$, $+1.89$]\\
200 images & Mean Euclidean error (px) & 5.08 & 6.94 & $+1.86$ [$+1.53$, $+2.08$]\\
50 images & PCK@5\% (\%) & 90.6 & 89.5 & $-1.08$ [$-1.43$, $-0.87$]\\
100 images & PCK@5\% (\%) & 93.3 & 91.5 & $-1.78$ [$-3.13$, $-1.15$]\\
200 images & PCK@5\% (\%) & 95.8 & 93.7 & $-2.13$ [$-2.63$, $-1.89$]\\
50 images & PCK@10\% (\%) & 93.9 & 93.8 & $-0.05$ [$-0.49$, $+0.58$]\\
100 images & PCK@10\% (\%) & 95.5 & 95.5 & $+0.03$ [$-0.49$, $+0.49$]\\
200 images & PCK@10\% (\%) & 97.4 & 97.5 & $+0.11$ [$-0.42$, $+0.39$]\\
50 images & PCK@20\% (\%) & 95.8 & 95.8 & $-0.04$ [$-0.53$, $+0.53$]\\
100 images & PCK@20\% (\%) & 96.9 & 96.9 & $-0.02$ [$-0.34$, $+0.25$]\\
200 images & PCK@20\% (\%) & 98.3 & 98.5 & $+0.17$ [$+0.04$, $+0.30$]\\
\space\bottomrule}
\subhead{b\quad Direct VLM benchmark subset (100 frames)}
\tbl{llrrr}{\toprule Training budget & Metric & Human-trained & Neon-trained & Neon $-$ Human [95\% CI]\\\midrule
50 images & PCK@5\% (\%) & 91.8 & 91.1 & $-0.68$ [$-1.67$, $+0.24$]\\
100 images & PCK@5\% (\%) & 95.4 & 92.9 & $-2.48$ [$-3.93$, $-1.24$]\\
200 images & PCK@5\% (\%) & 97.5 & 94.6 & $-2.89$ [$-3.86$, $-2.02$]\\
50 images & PCK@10\% (\%) & 95.3 & 95.0 & $-0.38$ [$-0.71$, $-0.18$]\\
100 images & PCK@10\% (\%) & 97.3 & 96.7 & $-0.60$ [$-1.18$, $+0.19$]\\
200 images & PCK@10\% (\%) & 98.7 & 98.0 & $-0.68$ [$-1.25$, $-0.23$]\\
50 images & PCK@20\% (\%) & 96.8 & 96.7 & $-0.10$ [$-0.41$, $+0.08$]\\
100 images & PCK@20\% (\%) & 98.3 & 97.9 & $-0.43$ [$-0.75$, $+0.04$]\\
200 images & PCK@20\% (\%) & 99.1 & 98.9 & $-0.20$ [$-0.33$, $-0.02$]\\
\space\bottomrule}
\endgroup

\clearpage\bookmarkfig{6}{Keypoint errors on held-out Mirror-mouse recordings}
\begin{center}\suppfig{\linewidth}{7}\end{center}
\figlegend{Keypoint errors on held-out Mirror-mouse recordings.}
{We trained paired DeepLabCut ResNet-50 models on the same 200 frames using either human or Gemini 4 Neon labels. We used the same three random seeds for both models and tested them on 253 frames from five held-out recordings. \textbf{a}, Error by keypoint and camera view. Points show the mean distance from the human label, in original image pixels, averaged across the three seeds. Results are shown separately for the side and mirror-reflected underside views. Bars show 95\% confidence intervals from 10,000 resamples of whole recordings, keeping models with the same seed paired. \textbf{b}, Distribution of keypoint errors. Curves show the percentage of predictions within each distance from the human label, pooling all 14 keypoints and three seeds. Of 10,278 eligible predictions per group, 10,250 had valid coordinates for human-trained models and 10,259 for Neon-trained models. Of those predictions, 95\% fell within 12.1 pixels of the human label for human-trained models and within 17.0 pixels for Neon-trained models.}

\clearpage
\pdfbookmark[1]{S8. Annotation prompts and model configurations}{prompts}
\parthead{S8\quad Annotation prompts and model configurations}

\PromptSection{1}{Benchmark and confidence-study prompts}
In the initial benchmark, each of the 13 models received 200 MARS requests (one for each of two mice in 100 images), 100 Mirror-mouse requests (each image contained both camera views) and 100 AP-10K requests (one cropped image per target animal). Each MARS request included the image and identified which mouse to annotate.

The confidence study used the same MARS and Mirror-mouse frames with three models. In the initial benchmark, confidence scores were optional. In the confidence study, models were explicitly asked to report the probability that each predicted keypoint lay within 10\% of the reference length from the human label.

The eight examples below show the prompts, required response formats and model replies for each dataset, camera-view arrangement and coordinate system.

\PromptSection{2}{MARS overhead view}
Each overhead image showed two interacting mice. The prompt identified the target mouse by coat colour (white or black) and requested seven keypoints. Prompts 1a and 1b show the same task for the white mouse using two coordinate systems: image pixels and a normalized $0$--$1{,}000$ scale.
\PromptFile{Prompt 1a. Overhead mouse, pixel coordinates}{direct_annotation/text/MARS/MARS_top_10906__white__pixels.txt}
\PromptFile{Prompt 1b. Overhead mouse, relative coordinates}{direct_annotation/text/MARS/MARS_top_10906__white__relative_1000.txt}

\PromptSection{3}{MARS frontal view}
Frontal images were recorded at the same time as the overhead images. Each prompt identified the target mouse by coat colour and requested 11 keypoints: the seven used in the overhead view plus the four paws.
\PromptFile{Prompt 2a. Frontal mouse, pixel coordinates}{direct_annotation/text/MARS/MARS_front_10906__white__pixels.txt}
\PromptFile{Prompt 2b. Frontal mouse, relative coordinates}{direct_annotation/text/MARS/MARS_front_10906__white__relative_1000.txt}

\PromptSection{4}{Mirror-mouse side and underside views}
Each image contained a side view of the mouse at the top and a mirror-reflected underside view at the bottom. A single prompt requested seven keypoints in each view, with all coordinates reported relative to the full image. The instructions distinguished keypoints that were partly hidden from those outside the frame.
\PromptFile{Prompt 3a. Side and underside views, pixel coordinates}{direct_annotation/text/Mirror-mouse/eval_001__mouse__pixels.txt}
\PromptFile{Prompt 3b. Side and underside views, relative coordinates}{direct_annotation/text/Mirror-mouse/eval_001__mouse__relative_1000.txt}

\PromptSection{5}{AP-10K animal images}
Each prompt showed a crop of the target animal, named its species and defined 17 keypoints. The definitions specified where to place hindlimb keypoints in animals that walk on the soles of their feet, on their toes or on hooves. Models could infer a hidden joint's position when the visible limb posture supported the estimate and were instructed to mark it as occluded.
\PromptFile{Prompt 4a. AP-10K target, pixel coordinates}{direct_annotation/text/AP-10K/000000000151__ap10k-204__pixels.txt}
\PromptFile{Prompt 4b. AP-10K target, relative coordinates}{direct_annotation/text/AP-10K/000000000151__ap10k-204__relative_1000.txt}

\PromptSection{6}{Coordinate systems}
In the initial benchmark, the seven OpenAI models and two Claude models reported coordinates in image pixels. The two Gemini models, Gemma 4 31B and Qwen 3.8 27B used a $0$--$1{,}000$ scale. Before scoring, we converted normalized coordinates to pixels in the original image or, for AP-10K, in the target crop.

\PromptSection{7}{Confidence scores}
In the initial benchmark, confidence scores were optional and the prompts did not specify a distance threshold. In the confidence study, we asked each model to report the probability that its predicted keypoint lay within 10\% of the mouse's projected nose-to-tail-base length from the human reference. This length was measured separately in each view.

Gemini 4 Neon, GPT-6.2 Astra and GPT-6 Luna each annotated the same 100 MARS images and 100 Mirror-mouse images (600 requests in total). Each MARS request covered both mice, and each Mirror-mouse request covered both views.
\PromptFile{Prompt 5. Event-defined confidence, both mice in the overhead view}{confidence/mars-top.txt}
\PromptFile{Prompt 6. Event-defined confidence, both mice in the frontal view}{confidence/mars-front.txt}
\PromptFile{Prompt 7. Event-defined confidence, both views of a Mirror-mouse}{confidence/mirror.txt}

\PromptSection{8}{JSON response formats and example replies}
In the initial benchmark, each response had to follow a predefined JSON schema for one animal. In the confidence study, we used each provider's JSON mode and described in the prompt how to group annotations in an \texttt{instances} array.

Below we show the complete JSON schema for the MARS overhead view and three unedited model replies. Coordinates are shown as the models returned them, before rescaling.
\PromptFile{Schema 1. Original MARS overhead annotation}{configuration/mars-overhead-schema.json}
\Needspace{10\baselineskip}
\PromptFile{Answer 1. Claude Fable 5.2, original MARS overhead request}{direct_annotation/examples/MARS/overhead-white-fable-answer.txt}
\PromptFile{Answer 2. GPT-6.2 Astra, explicit-confidence Mirror-mouse request}{confidence/examples/mirror-astra.txt}
\PromptFile{Answer 3. GPT-6 Luna, same explicit-confidence Mirror-mouse request}{confidence/examples/mirror-luna.txt}

\PromptSection{9}{Model identifiers and settings}
We used the same settings for each model across all three datasets (39 runs in total). Each model received images at their original resolution and returned keypoint coordinates in JSON format.
\smallskip
\bookmarktbl{5}{Model identifiers, providers, coordinate systems and reasoning settings}
\tablelegend{Model identifiers, providers, coordinate systems and reasoning settings.}
{We queried OpenAI models directly using default sampling settings. For all other models, we used OpenRouter with a fixed provider and a 4,096-token output limit.}
{\small\setlength{\tabcolsep}{4pt}
\tbl{lllc}{\toprule Requested identifier & Actual upstream & Coordinates & Reasoning\\\midrule
\texttt{gpt-6.2-astra} & OpenAI & Pixels & Low\\
\texttt{gpt-6-astra} & OpenAI & Pixels & Low\\
\texttt{gpt-6.2-sol} & OpenAI & Pixels & Low\\
\texttt{gpt-6.1-sol} & OpenAI & Pixels & Low\\
\texttt{gpt-6-sol} & OpenAI & Pixels & Low\\
\texttt{gpt-6.1-terra} & OpenAI & Pixels & Low\\
\texttt{gpt-6-luna} & OpenAI & Pixels & Low\\
\texttt{google/gemini-4-neon} & Google AI Studio & $0$--$1{,}000$ & Low\\
\texttt{google/gemini-4-carbon} & Google AI Studio & $0$--$1{,}000$ & Low\\
\texttt{anthropic/claude-opus-5.5} & Anthropic & Pixels & Low\\
\texttt{anthropic/claude-fable-5.2} & Anthropic & Pixels & Low\\
\texttt{google/gemma-4-31b-it} & Parasail (FP8) & $0$--$1{,}000$ & Disabled\\
\texttt{qwen/qwen3.8-27b} & Chutes (FP8) & $0$--$1{,}000$ & Disabled\\\bottomrule}}
\clearpage
\parthead{S8.9\quad Model identifiers and settings (continued)}
\noindent\textbf{Direct benchmark.}
Of 5,200 requests across 13 models and three datasets, 5,197 returned a complete response. We ran the MARS benchmark on 30 November--1 December 2026 and the Mirror-mouse and AP-10K benchmarks on 2 December 2026.

\smallskip
\noindent\textbf{Confidence study.}
On 5 December 2026, we queried Gemini 4 Neon through the Google Gemini API and GPT-6.2 Astra and GPT-6 Luna through the OpenAI Responses API. All three models received full-resolution images and returned JSON responses using a $0$--$1{,}000$ coordinate grid. We used low thinking or reasoning settings and an 8,192-token output limit. The OpenAI models used the high image-detail setting. Each prompt specified the response format and asked for the probability that each keypoint was within 10\% of the projected nose-to-tail-base length from the human reference.

\smallskip
\noindent\textbf{DeepLabCut training labels.}
We trained DeepLabCut ResNet-50 models on sets of 50, 100 or 200 Mirror-mouse frames drawn from 14 recordings. The three validation recordings and five test recordings were kept separate from training. For the Neon labels, we used 10 responses from prompt development and 190 subsequent Gemini API responses, all generated with the same 14-keypoint prompt, low thinking setting and 4,096-token limit. Neon returned usable coordinates for 199 of the 200 frames. All 100 frames used in the direct Mirror-mouse benchmark were reserved for testing.

\subhead{Dataset sources and licences}
\seclabel{MARS.}{We used the pose annotation archive (v1.0, CC BY-NC 4.0) accompanying Segalin et al. (2021). \href{https://doi.org/10.22002/D1.2011}{Annotation archive} $\cdot$ \href{https://doi.org/10.7554/eLife.63720}{Original study}}
\smallskip
\seclabel{Mirror-mouse.}{We used the dataset released by Whiteway et al. (2024, Figshare v1, CC BY 4.0), based on locomotion recordings from Warren et al. (2021) and curated for benchmarking by Biderman et al. (2024). \href{https://doi.org/10.6084/m9.figshare.24993315.v1}{Dataset} $\cdot$ \href{https://doi.org/10.7554/eLife.63596}{Original recordings} $\cdot$ \href{https://doi.org/10.1038/s41592-024-02319-1}{Benchmark study}}
\smallskip
\seclabel{AP-10K.}{We used the dataset and keypoint definitions released by Yu et al. (2021, NeurIPS Datasets and Benchmarks) under CC BY 4.0.}

\end{document}